%% file: main.tex
\documentclass[10pt,twocolumn,letterpaper]{article}

\usepackage{wacv}

\input{preamble}

\definecolor{wacvblue}{rgb}{0.21,0.49,0.74}
\usepackage[breaklinks,colorlinks,allcolors=wacvblue]{hyperref}

\hypersetup{
  pdftitle={ConVeRT: Verifying Offline VLM Constraints for Weather-Aware Driving Policy Fine-Tuning},
  pdfauthor={Hao Cheng, Zhouqiao Zhao, Zijin Wang, Xishun Liao}
}
\def\wacvPaperID{21}
\def\confName{WACV}
\def\confYear{2027}

\title{ConVeRT: Verifying Offline VLM Constraints for\\Weather-Aware Driving Policy Fine-Tuning}

\author{Hao Cheng\textsuperscript{1}\quad Zhouqiao Zhao\textsuperscript{2}\quad Zijin Wang\textsuperscript{1}\quad Xishun Liao\textsuperscript{1}\thanks{Corresponding author.}\\[3pt]
\textsuperscript{1}University of Central Florida, USA\qquad
\textsuperscript{2}Loyola Marymount University, USA\\[3pt]
{\ttfamily\small hao.cheng@ucf.edu, bridge.zhao@lmu.edu, zijin.wang@ucf.edu, xishun.liao@ucf.edu}
}

\AddToShipoutPicture*{%
  \AtTextLowerLeft{%
    \put(0,-16){%
      \parbox[t]{\textwidth}{%
        \normalfont\footnotesize\raggedright
        \textcopyright~\confYear{} IEEE. Personal use of this material is permitted.
        Permission from IEEE must be obtained for all other uses, in any current or
        future media, including reprinting/republishing this material for advertising
        or promotional purposes, creating new collective works, for resale or
        redistribution to servers or lists, or reuse of any copyrighted component
        of this work in other works.%
      }%
    }%
  }%
}

\begin{document}
\maketitle

\begin{abstract}
Vision-language models (VLMs) can reason about driving scenes but are too slow for a control loop, while reinforcement learning (RL) planners run in real time with safety thresholds set by hand. We let a frozen VLM propose scene-dependent driving constraints offline from nuScenes frames and fine-tune an RL planner under them, so that only the planner runs at test time. The VLM selects constraints from a fixed catalog and sets their thresholds, and a rule-based verifier rejects proposals that fall below safety floors, omit a required constraint, are looser in rain or at night than clear-weather limits, or fail a simplified one-second check. We fine-tune the pretrained CaRL planner with PPO-Lagrangian in CARLA, where rain lowers tire friction and darkness limits visibility, and compare the VLM constraints with a hand-written weather table. After reward-only fine-tuning, the planner runs red lights in 38\% of episodes in Town05, which was held out during fine-tuning. The constrained groups share a red-light cost and run red lights less often. Constraints from either source reduce collisions relative to CaRL but cost progress, depending on the cap on the Lagrange multipliers; most rate multipliers reach this cap, and the rate budgets are not met. At the lower cap, planners fine-tuned under either source reach similar driving scores, but those under VLM constraints have fewer collisions (pooled over settings and seeds, 0.15 vs.\ 0.29 per km) and drive more slowly. This advantage does not appear when all six groups are retrained with weather inputs to the actor, so we do not attribute it to the VLM's judgement. Success varied less across seeds with the verifier only in the original higher-cap runs.
\end{abstract}

\section{Introduction}
\label{sec:intro}

Vision-language models (VLMs) can describe driving scenes, point out hazards and suggest appropriate behavior~\cite{sima2024drivelm,tian2024drivevlm,shao2024lmdrive}, but they are large and slow.
DriveVLM pairs its VLM with a conventional planner because the VLM has limited spatial reasoning and high computational cost~\cite{tian2024drivevlm}.
Even when a VLM guides a controller, it runs asynchronously and at a lower rate than the control loop, so its guidance can lag behind changes in the scene~\cite{long2024vlmmpc,yang2026vlmcase}. 
RL planners make the opposite trade-off. They are fast but have no language-based reasoning about the scene. 
Roach~\cite{zhang2021roach}, Think2Drive~\cite{li2024think2drive} and CaRL~\cite{jaeger2025carl} run a far smaller network at every step and are among the strongest planners in the CARLA simulator~\cite{dosovitskiy2017carla}.
What they treat as safe, however, is set by hand through reward terms and fixed penalty thresholds, and these choices stay the same in every scene and weather. Safe RL for driving has also often relied on hand-designed rules and costs~\cite{isele2018safe,gu2024review}.

\begin{figure*}[t]
  \centering
  \includegraphics[width=\linewidth]{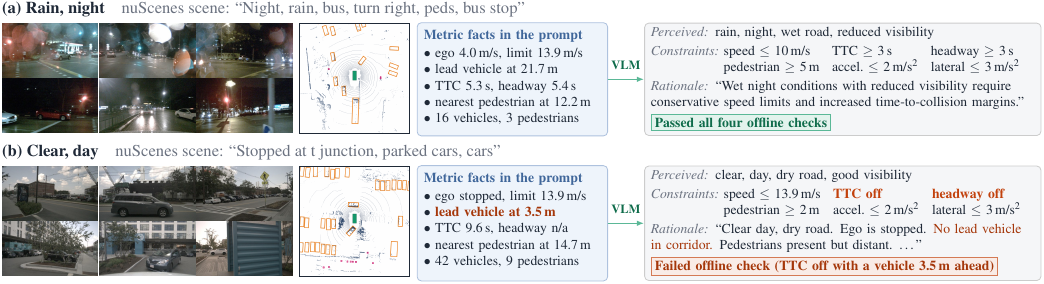}
  \caption{Two training frames with their camera images, the LiDAR sweep seen from above, the metric quantities given to the VLM and its answer (rationale excerpted). (a) On a rainy night near a bus stop, the VLM asks for longer gaps and more pedestrian clearance. The proposal passes the offline checks. (b) A minivan stands 3.5\,m ahead, but the VLM leaves TTC off. The proposal fails the offline activation check.}
  \label{fig:teaser}
\end{figure*}

Hand-written rules are hardest to get right when good behavior depends on both the weather and the scene: a
longer time headway on a wet road, a lower speed on a wet curve, more clearance near a bus stop at night. A table that maps the
weather to a set of limits is easy to write, but it gives every scene in the same weather the same limits without context, whether the road is straight and empty or curved and crowded. Writing rules for every kind of scene by hand does not scale. A VLM, by contrast, can reason about each scene and adapt the limits to it. We therefore ask whether a VLM, used offline, can propose such scene-dependent constraints in place of a weather table, and what an RL planner fine-tuned under them gains in safety and loses in progress.

In ConVeRT, we cast policy fine-tuning as a constrained Markov decision process (CMDP)~\cite{altman1999cmdp}, in which the planner maximizes its driving reward while keeping expected constraint violations within budgets. Offline, a frozen VLM reads nuScenes~\cite{caesar2020nuscenes} frames, selects the applicable constraints from a catalog of six types (speed, time to collision, headway, pedestrian clearance, acceleration and lateral acceleration), and sets their thresholds. A rule-based verifier screens these proposals, and those that pass its static checks are indexed by weather and scene features for retrieval. We then fine-tune CaRL with PPO-Lagrangian in CARLA, where, unlike in the setups of the planners above, rain lowers tire friction and darkness limits visibility. At each simulator step during training, we retrieve the nearest entry and check it against the current state before computing costs. If it is too far away or fails the check, we use the hand-written weather table. Three further constraints, on collisions, leaving the road and red lights, are always active. Within each comparison, the fine-tuned groups share the initial CaRL weights, driving reward and actor inputs. The constrained groups also share budgets and allowed violation rates.

In our experiments, reward-only fine-tuning increases red-light running, and constraints from either source lower collisions but make the planner cautious, more so at the higher cap. At the lower cap, the VLM constraints have fewer collisions than the table at similar driving scores, but this difference does not appear in a second set of runs with weather inputs to the actor (\cref{sec:results}). Our contributions are:
\begin{enumerate}
  \item We propose a pipeline in which a frozen VLM suggests weather- and scene-dependent constraints offline, a rule-based verifier screens them, and an RL planner is fine-tuned under them; only the planner runs at deployment.
  \item We compare reward-only fine-tuning, two hand-written baselines and three VLM variants under weather-dependent friction and visibility using Leaderboard and surrogate safety metrics.
  \item We analyze the safety--progress trade-off, what the verifier changes, and why the multipliers saturate.
\end{enumerate}

\section{Related Work}
\label{sec:related}

\begin{figure*}[t]
  \centering
  \includegraphics[width=\linewidth]{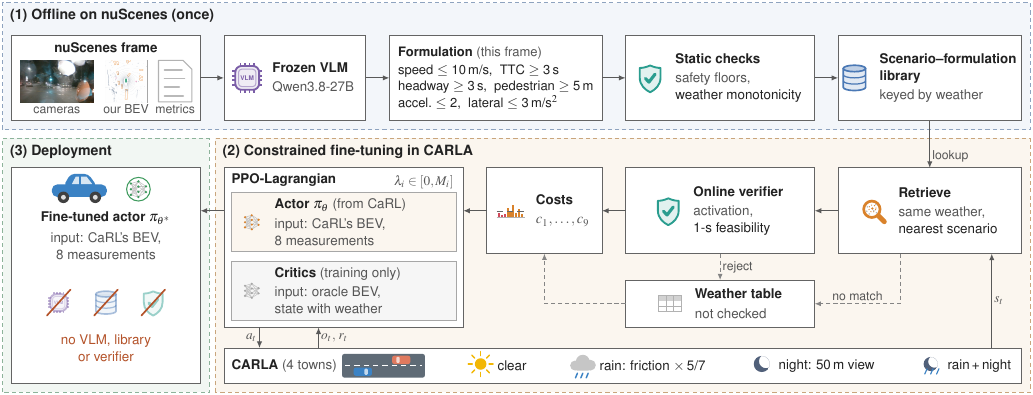}
  \caption{Framework. (1) Offline, a frozen VLM proposes a constraint formulation for each nuScenes frame (shown: the frame of \cref{fig:teaser}a), and static checks keep for retrieval the proposals that respect the safety floors and weather monotonicity. (2) In CARLA, the formulation for the current state is retrieved, checked again and turned into costs for PPO-Lagrangian fine-tuning; otherwise the unchecked weather table is used. In our main runs, only the critics receive the weather. (3) Only the fine-tuned actor is deployed.}
  \label{fig:pipeline}
\end{figure*}

\paragraph{RL planners and safe RL for driving.}
Roach~\cite{zhang2021roach} trains a PPO expert on a privileged bird's-eye view (BEV) to teach a camera-based agent, and its weather presets change only the student's camera images. Think2Drive~\cite{li2024think2drive} and CarDreamer~\cite{gao2025cardreamer} train in learned world models, VLM-RL~\cite{huang2025vlmrl} uses a VLM for a semantic reward, and CaRL~\cite{jaeger2025carl} trains PPO with a simple reward that penalizes speeding and short TTC with fixed thresholds. Safe RL has also been applied to driving with hand-designed rules~\cite{isele2018safe,gu2024review}. None of these papers reports lowering tire friction in rain, and Roach, Think2Drive and CaRL keep their safety thresholds fixed in every scene and weather. Our planner is fine-tuned with weather-dependent friction and visibility, under thresholds that depend on both the weather and the scene.

\paragraph{Constrained RL.}
CMDPs~\cite{altman1999cmdp} add expected-cost constraints to an MDP. Common solvers include constrained policy optimization~\cite{achiam2017cpo}, reward-constrained policy optimization~\cite{tessler2019rcpo} and the PPO-Lagrangian baseline of Safety Gym~\cite{ray2019safetygym}, and PID control damps the oscillation of the multipliers~\cite{stooke2020pid}. Constrained RL has zero duality gap under mild conditions~\cite{paternain2019zero}, and primal-dual methods converge under various assumptions~\cite{borkar2005actor,ding2020npgpd,moskovitz2023reload}. We keep the solver standard and change only the source of the constraints.

\paragraph{Language models for driving and for objectives.}
Language models answer questions about driving scenes~\cite{sima2024drivelm}, plan trajectories~\cite{mao2023gptdriver,tian2024drivevlm}, drive in closed loop~\cite{shao2024lmdrive} and guide a model predictive controller~\cite{sha2023languagempc}. They also write reward functions~\cite{ma2024eureka,xie2024text2reward,yu2023language2rewards}, and safe RL has used constraints stated in natural language~\cite{yang2021nlconstraints,lou2024freeform} or cost functions written by a language model~\cite{wang2024e2cfd}. Closest to our work, VLM-MPC~\cite{long2024vlmmpc} lets a VLM set the speed and headway of a model predictive controller and is tested on nuScenes at night and in rain, and VLM-CASE~\cite{yang2026vlmcase} maps VLM labels of road surface, weather and lighting to friction and visibility values for a safety envelope in CARLA. In both, the VLM runs while the car is driving; ours runs only offline, and its checked proposals train a learned planner.

\paragraph{Rules and safety measures.}
Rulebooks~\cite{censi2019rulebooks} order driving rules by priority, least-violating control~\cite{tumova2013least} breaks lower-priority rules as little as possible, and RSS~\cite{shalevshwartz2017rss} derives safe distances from worst-case braking. Our verifier is much simpler, with a one-second braking check in the spirit of RSS. For evaluation we use surrogate safety measures from traffic engineering: time to collision~\cite{minderhoud2001ttc}, post-encroachment time~\cite{allen1978pet} and hard braking~\cite{simonsmorton2013}.

\section{Method}
\label{sec:method}

As shown in \cref{fig:pipeline}, the proposed method has three stages. 
Offline, a frozen VLM proposes constraints for nuScenes frames, and a rule-based verifier screens them.
During fine-tuning in CARLA, the nearest proposal that passed the static checks is retrieved at every step, checked against the current state and turned into costs for PPO-Lagrangian.
At deployment, only the fine-tuned planner runs.

\paragraph{Problem.}
We fine-tune a policy $\pi$ on the CMDP
\begin{equation}
\max_{\pi} J_R(\pi)\quad \text{s.t.}\quad
J_{C_i}(\pi)=\mathbb{E}_{\pi}\Big[\sum_{t=0}^{T-1} \big(c_{i,t}-b_i(s_t)\big)\Big]\le d_i
\label{eq:cmdp}
\end{equation}
for $i=1,\dots,9$, where $t$ counts 20\,Hz simulator steps, $T$ is the episode length, $c_{i,t}\in\{0,1\}$ marks
a violation at step $t$, and the sum is not discounted. Three constraints are always on, namely collision,
leaving the drivable area and running a red light, with budgets $d_i$ of 0.05, 0.2 and 0.05 events per episode
and no allowance ($b_i=0$); collisions and road departures end the episode. The other six are rate constraints with $d_i=0$ and an allowance $b_i(s_t)$ per
simulator step, so that, roughly, at most a share $b_i$ of the steps may violate them. The constraint formulation
for state $s_t$ decides whether a rate constraint is active and with which threshold, and an inactive
constraint adds neither cost nor allowance.

\paragraph{Constraint catalog.}
The catalog is fixed because each constraint needs its own cost, cost critic and multiplier. A step counts as a speed
violation when the speed exceeds the smaller of the proposed cap and the road limit, as a TTC or headway
violation when the time to collision or the time gap to the lead vehicle in the ego corridor is below the
threshold (TTC is infinite without closing speed, and headway is not counted below 1\,m/s), and as a pedestrian violation when any pedestrian is closer than the threshold. The acceleration
constraint counts longitudinal acceleration above its maximum (braking never counts), and the lateral
constraint counts speed times the magnitude of the yaw rate above its maximum. The allowed rates are listed in \cref{tab:weather}.

\paragraph{Weather table.}
For the hand-written baseline, we fixed the limits for each weather class before training
(\cref{tab:weather}). The headway and rain-speed limits are inspired by a driver handbook~\cite{cadmv2025handbook} (a three-second gap, more distance and lower speed on wet roads); the extra second in rain or at night and the
10\,km/h reduction in rain are our own fixed choices, and the lateral limits are half of the friction limit.

\begin{table}[t]
  \centering\footnotesize
  \setlength{\tabcolsep}{4pt}
  \begin{tabular}{@{}lcccc@{}}
    \toprule
    & Clear & Rain & Night & Allowed rate \\
    \midrule
    Speed cap & limit & limit $-$ 10\,km/h & limit & 0.005 \\
    TTC (s) & $\ge$ 2 & $\ge$ 3 & $\ge$ 2.5 & 0.002 \\
    Headway (s) & $\ge$ 3 & $\ge$ 4 & $\ge$ 4 & 0.01 \\
    Pedestrian (m) & $\ge$ 2 & $\ge$ 2.5 & $\ge$ 3.5 & 0.001 \\
    Acceleration (m/s$^2$) & $\le$ 3 & $\le$ 2 & $\le$ 3 & 0.005 \\
    Lateral acc.\ (m/s$^2$) & $\le$ 3.4 & $\le$ 2.5 & $\le$ 3.4 & 0.005 \\
    \bottomrule
  \end{tabular}
  \caption{Hand-written weather table. For rain at night we take the stricter value. A weather-independent baseline uses the clear column in
  every weather; the verifier's monotonicity check compares with it. All groups share the allowed rate $b_i$ per simulator
  step.}
  \label{tab:weather}
\end{table}

\paragraph{Proposals from real scenes.}
Estimating ego speed requires a previous keyframe, so we drop the first keyframe of each nuScenes training and validation scene and keep every fourth of the remaining ones. For each kept keyframe we render a BEV ourselves from the LiDAR sweep, the annotated boxes and the map, and compute metric quantities from the annotations and ego poses: gap, closing speed, TTC and headway to the lead vehicle, nearest pedestrian clearance, path curvature and the numbers of vehicles and pedestrians. The VLM, Qwen3.8-27B~\cite{qwen2026qwen38card} from the Qwen3 family~\cite{yang2025qwen3} (revision \texttt{1d4bf0f}, bfloat16, vLLM~0.30.0~\cite{kwon2023vllm}), receives the six camera images, the BEV and these quantities (\cref{fig:teaser}). The prompt contains neither the weather table nor the weather tag (dry or rain, day or night) of the nuScenes scene description. Besides the inputs, it gives only the answer format with a broad range for each threshold (e.g., 0--10\,s for TTC and headway), an assumed 50\,km/h limit (nuScenes has no speed-limit labels), generic guidelines and a note that a verifier checks one-second feasibility, but not the floors or other checks. After stating the conditions it perceives, the model answers in JSON with the activation and threshold of each rate constraint. We build one scenario--formulation library with thinking off (greedy decoding, at most 1{,}024 new tokens) and one with thinking on (temperature 0.6, top-$p$ 0.95, top-$k$ 20, at most 16{,}384 tokens, a fixed seed per request). The model returned zero allowed violation rates for 97\% of active constraints, so all groups use common fixed allowances and the VLM sets only activation and thresholds. The library holds the 6{,}858 training frames, keyed by the weather tag; the 1{,}468 validation frames are used only for auditing.

\paragraph{Verifier.}
We call a formulation \emph{verified} when it passes four rule-based checks. This is a screen in a simplified
model, not a safety proof. The checks run in order, and the first failure is reported.
(1)~\emph{Floors:} speed must be constrained, TTC and headway thresholds must be at least 1\,s and pedestrian
clearance at least 1\,m.
(2)~\emph{Activation:} the scene requires some constraints: pedestrian clearance when a pedestrian is within
30\,m, TTC when a lead vehicle is within 60\,m, and lateral acceleration when the path curvature exceeds
0.02\,m$^{-1}$.
(3)~\emph{Weather monotonicity:} in rain or at night, each active threshold must be at least as strict as its
value in the Clear column of \cref{tab:weather}. The verifier uses these hand-written values regardless of what
the VLM would propose for the same scene in clear weather.
(4)~\emph{Feasibility:} the ego vehicle is given one constant longitudinal acceleration $a$ for the next second,
with braking limited by the tires of the current surface (6.0\,m/s$^2$ dry, 4.2\,m/s$^2$ wet) and acceleration
by 3\,m/s$^2$ and the proposed maximum. Other actors keep their current velocity. At $t=1/3$, $2/3$ and 1\,s,
the speed must stay below the cap, which includes the curve speed $\sqrt{a_{\text{lat}}^{\max}/\kappa}$ for the
curvature magnitude $\kappa$ of the path ahead, and the gap to every vehicle or pedestrian in the ego corridor (half the summed
widths plus 0.5\,m) must stay non-negative. At $t=1$\,s the TTC, headway and pedestrian thresholds must hold
again. Every condition is linear in $a$, so the feasible values of $a$ form an interval, which we compute in
closed form; on 3{,}000 random states the result matched the HiGHS LP solver~\cite{huangfu2018highs}.
This model is coarser than the training costs: it looks at three instants only, it measures pedestrian clearance
as a longitudinal gap inside the corridor, whereas the cost uses the distance to any pedestrian, and it replaces
the lateral cost (speed times yaw rate) by a speed cap for the current curvature.
Checks 1 and 3 do not depend on the traffic, so we also apply them to the whole library before training; all
four run online on the retrieved entry.

\paragraph{Retrieval in CARLA.}
At each simulator step (20\,Hz), we determine the weather class from CARLA's weather parameters. Among
the library entries of that class we take the nearest one in a 7-d feature space (ego speed, lead
gap, closing speed, pedestrian clearance, vehicle and pedestrian counts, curvature), provided the Euclidean distance
is at most 0.8. Each feature is divided by a fixed scale (25\,m/s, 60\,m, 20\,m/s, 30\,m, 20, 10 and 0.05\,m$^{-1}$) and clipped, and a missing lead vehicle counts as the largest gap with zero closing speed. If no entry is close enough or the nearest one fails the online checks, we use the hand-written limits for the
current weather. The verifier does not check these fallback limits.

\paragraph{PPO-Lagrangian fine-tuning.}
The planner decides at 10\,Hz and holds each action for two simulator steps, so the reward and the costs of a
decision $k$ are sums over two steps. For a rate constraint, the decision-level cost $\tilde c_{i,k}$, the sum
of $c_{i,t}-b_i(s_t)$ over the two steps, therefore lies in $[-2b_i,2]$. We use PPO~\cite{schulman2017ppo} with
one reward critic and nine cost critics, each with its own GAE~\cite{schulman2016gae}. The cost critics are
discounted with $\gamma_C=0.99$, like the reward. After each rollout of 1{,}024 decisions, the actor is updated
with the combined advantage, normalized over the batch, and each multiplier takes a projected step on the
undiscounted costs of the episodes completed in the rollout:
\begin{equation}
A_k = A^R_k-\sum_i\lambda_i A^{C_i}_k ,\qquad
\lambda_i \leftarrow \Pi_{[0,M_i]}\Big(\lambda_i+\eta\,\frac{\hat J_{C_i}-d_i}{\sigma_i}\Big),
\label{eq:dual}
\end{equation}
where $\hat J_{C_i}$ is the mean of the episode sums in \cref{eq:cmdp} and $\eta=0.05$. The scale $\sigma_i$ is 1
for the always-on constraints and $H=1{,}200$ simulator steps (the 60\,s time limit, not the steps actually driven) for the rate constraints. The actor thus follows discounted cost advantages
while the multipliers respond to undiscounted episode costs. This is the usual PPO-Lagrangian heuristic, not an
exact method for \cref{eq:cmdp}.

In our main runs, the actor is CaRL's network with its own inputs (a 10-channel BEV that CaRL's code renders from the CARLA map and actors, and 8 measurements), the same in every group, so that every group starts from the released policy. Following the asymmetric actor-critic of Pinto et al.~\cite{pinto2018asymmetric}, the critics receive privileged state that the actor does not get: an oracle BEV that we rasterize from the CARLA ground truth and a 19-d state that includes four weather features (precipitation, road wetness, fog density and a night flag). The critics are used only during training. The policy never sees the formulation, the
VLM or the verifier. The caps $M_i$ are 10 for the three always-on constraints and 1 for the six rate constraints in the main runs (1/6 in an ablation). A multiplier at its cap turns its constraint into a fixed penalty of $M_i$ per unit of excess cost, so the cap limits how strongly violations are penalized, and our training does not guarantee that the constraints are met.

We also fine-tuned all six groups a second time (18 runs), with the constrained groups at cap 1/6 and the four weather features appended to the actor's measurements. The new input weights start at zero, so these runs also start from CaRL's policy. \Cref{sec:results} reports these runs separately.

\section{Experimental Setup}
\label{sec:setup}

\begin{table}[t]
  \centering\footnotesize
  \setlength{\tabcolsep}{3pt}
  \begin{tabular}{@{}lll@{}}
    \toprule
    ID & Constraints & Question \\
    \midrule
    CaRL & none (pretrained, frozen) & reference baseline \\
    B0 & reward only ($\lambda=0$) & are constraints needed? \\
    B1 & fixed clear-weather limits & classic CMDP baseline \\
    B2 & weather table (\cref{tab:weather}) & does weather dependence help? \\
    M1 & VLM library, unverified & what does the verifier add? \\
    \textbf{M2} & VLM library, verified (\textbf{main}) & VLM vs.\ weather table \\
    M3 & as M2, built with thinking & does thinking help? \\
    \bottomrule
  \end{tabular}
  \caption{Experiment groups. B0--M3 share the initial CaRL weights, driving reward and actor inputs within each comparison. B1--M3 also share the cost budgets. The released CaRL checkpoint serves as the reference.}
  \label{tab:groups}
\end{table}

\begin{figure*}[t]
  \centering
  \includegraphics[width=\linewidth]{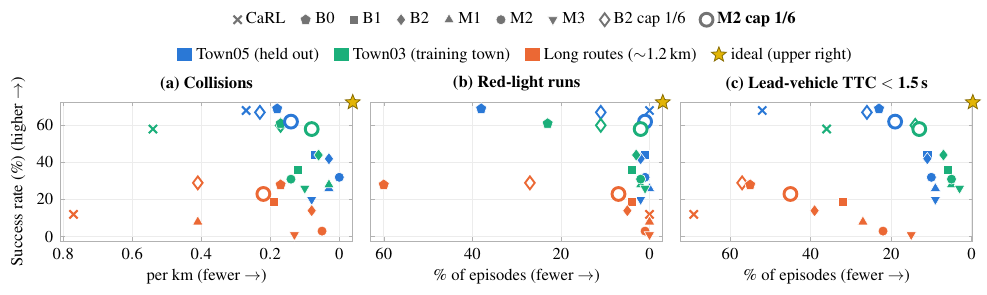}
  \caption{Success rate against (a) collisions per km, (b) the share of episodes with a red-light run (Leaderboard definition) and (c) the share of episodes with a minimum TTC below 1.5\,s to the lead vehicle, for each group (marker) in each test setting (color); means over 3 seeds, CaRL is one released checkpoint. Safety-event rates decrease to the right. The star marks the direction of higher success and fewer events. B1--M3 use rate-multiplier cap 1 (filled markers); open markers show B2 and M2 at cap 1/6. (1) At cap 1, most constrained runs sit in the lower right: few events, but low success. (2) Among CaRL, B0 and the two low-cap groups, M2 (large open circles) has the lowest share of episodes with a short TTC in all three settings and the fewest collisions per km in Town05 and Town03. (3) Reward-only fine-tuning (B0) runs red lights in 23--60\% of the episodes, M2 at cap 1/6 in 1--7\%.}
  \label{fig:safety}
\end{figure*}

\paragraph{Simulation.}
We use CARLA 0.9.16 and train in Town01, Town02, Town03 and Town10HD, with one simulator per town. Training routes are about 200\,m long with a 60\,s
limit (1{,}200 simulator steps) and include car following, a braking lead vehicle, a crossing pedestrian and
background traffic.

\paragraph{Weather and friction.}
Each training episode samples one of four weather classes, clear, rain, night and rain at night, and one of the matching CARLA presets (for example ClearNoon, HardRainNoon, ClearNight and WetNight). CARLA renders no images in our runs and its presets do not change the vehicle dynamics, so we add two effects. In rain we multiply the tire-friction scale of the ego vehicle's wheels by 5/7, the ratio of nominal wet and dry friction coefficients (0.5 and 0.7), to reduce grip. At night we use a 50\,m visibility cutoff, a simple stand-in for darkness: vehicles and pedestrians farther away are removed from the actor's and critics' BEVs. The weather class is read from the CARLA weather parameters (precipitation, road wetness and sun altitude). The four weather features of the critic state are precipitation, road wetness and fog density, each divided by 100, and a night flag from the sun altitude. The costs and the verifier always use the full scene.

\paragraph{Training.}
All fine-tuned groups (\cref{tab:groups}) use the same PPO settings. The camera images and other VLM inputs are used only offline. The reward follows Roach~\cite{zhang2021roach}. It rewards tracking a target speed
of 0.8 times the road limit (lowered near a lead vehicle, a pedestrian in the path or a red stop line) and route progress, with small penalties for lateral and heading error, jerky actions and standing still on
a free road. Each run takes $10^6$ CaRL decisions ($2\cdot10^6$ simulator steps, about 7.5\,h on one V100), with
an actor learning rate of $10^{-5}$, a PPO clip of 0.1 and a KL target of 0.01. The critics are trained alone for
the first 50k decisions, and the multipliers stay at zero for the first 100k decisions. Each group has three seeds.

\paragraph{Evaluation.}
We evaluate the deterministic policy in three settings, with the same episode seeds for every group: Town05 (96
episodes per seed: four scenarios, four weather conditions, six repetitions); Town03, a training town, with new
seeds; and 32 long routes of about 1.2\,km in Town05 with background traffic and crossing pedestrians. Town05 is
held out from our fine-tuning, but CaRL was pretrained on Towns 1--7 and 10~\cite{jaeger2025carl}, so Town05
measures transfer after fine-tuning, not generalization to an unseen map. CaRL-based policies get twice the
training time limit because they do not observe the remaining time. An episode ends on success (95\% route completion), at the first collision or road departure, at the time limit (on long routes the route length divided by 3.33\,m/s, before doubling), or when the car is stuck below 0.2\,m/s for 20\,s on a free road (60\,s on long routes) or for 60\,s for any reason. We report success, a driving score in $[0,1]$ that
multiplies each episode's route completion by the Leaderboard~2.0 penalties for collisions and red-light runs~\cite{carla2023leaderboard} (stop signs are not checked) and is averaged over episodes, collisions
per km, the share of episodes with a red-light run as counted by the Leaderboard, mean speed (including stops) and the share of
episodes that end stuck. Collisions per km are averaged over seeds; pooled values divide total collisions by total distance. Per-km measures are sensitive to speed and to early termination, so we read them together with speed and the stuck share. As surrogate
safety measures we report the share of episodes with a minimum TTC below 1.5\,s, the share of episodes with a post-encroachment time (PET) below 1.5\,s to a pedestrian (pedestrian-crossing episodes on the short routes, all long routes; an episode in which the car and a pedestrian never occupy the same cell counts as non-critical), and hard-braking events (deceleration of at least 0.45\,$g$) per km. 

\section{Results}
\label{sec:results}

\providecommand{\sd}[1]{{\scriptsize$\pm$#1}}
\begin{table*}[t]
  \centering\small
  \setlength{\tabcolsep}{3.6pt}
  \begin{tabular}{@{}lccccccccccccccc@{}}
    \toprule
    & \multicolumn{5}{c}{Town05 (held out)} & \multicolumn{5}{c}{Town03} & \multicolumn{5}{c}{Long routes} \\
    \cmidrule(lr){2-6}\cmidrule(lr){7-11}\cmidrule(l){12-16}
    & Succ. & DS & Coll. & Red & Speed & Succ. & DS & Coll. & Red & Speed & Succ. & DS & Coll. & Red & Speed \\
    \midrule
    CaRL & 0.68 & 0.76 & 0.27 & 0.00 & 3.4 & 0.58 & 0.67 & 0.54 & 0.02 & 4.5 & 0.12 & 0.37 & 0.77 & 0.00 & 4.5 \\
    B0 & 0.69 & 0.64 & 0.18 & 0.38 & 3.3 & 0.61 & 0.64 & 0.17 & 0.23 & 3.8 & 0.28 & 0.29 & 0.17 & 0.60 & 4.4 \\
    & \sd{.11} & \sd{.05} & \sd{.04} & \sd{.23} & \sd{0.7} & \sd{.09} & \sd{.04} & \sd{.11} & \sd{.12} & \sd{0.3}
      & \sd{.11} & \sd{.08} & \sd{.13} & \sd{.20} & \sd{1.0} \\
    \midrule
    B2, cap 1 & 0.42 & 0.58 & 0.03 & 0.02 & 1.7 & 0.44 & 0.56 & 0.06 & 0.03 & 2.4 & 0.14 & 0.37 & 0.08 & 0.05 & 2.0 \\
    & \sd{.07} & \sd{.06} & \sd{.05} & \sd{.02} & \sd{0.1} & \sd{.04} & \sd{.03} & \sd{.05} & \sd{.02} & \sd{0.2}
      & \sd{.08} & \sd{.07} & \sd{.07} & \sd{.02} & \sd{0.5} \\
    M2, cap 1 & 0.32 & 0.48 & 0.00 & 0.01 & 1.5 & 0.31 & 0.40 & 0.14 & 0.02 & 1.9 & 0.03 & 0.22 & 0.05 & 0.01 & 1.7 \\
    & \sd{.10} & \sd{.07} & \sd{.00} & \sd{.01} & \sd{0.2} & \sd{.07} & \sd{.06} & \sd{.14} & \sd{.01} & \sd{0.3}
      & \sd{.03} & \sd{.08} & \sd{.09} & \sd{.02} & \sd{0.4} \\
    B2, cap 1/6 & 0.67 & 0.73 & 0.23 & 0.11 & 2.9 & 0.60 & 0.67 & 0.17 & 0.11 & 3.6 & 0.29 & 0.41 & 0.41 & 0.27 & 4.2 \\
    & \sd{.05} & \sd{.08} & \sd{.18} & \sd{.17} & \sd{0.2} & \sd{.05} & \sd{.01} & \sd{.05} & \sd{.13} & \sd{0.4}
      & \sd{.08} & \sd{.16} & \sd{.17} & \sd{.36} & \sd{0.7} \\
    M2, cap 1/6 & 0.62 & 0.74 & 0.14 & 0.01 & 2.7 & 0.58 & 0.67 & 0.08 & 0.02 & 3.2 & 0.23 & 0.48 & 0.22 & 0.07 & 3.4 \\
    & \sd{.07} & \sd{.02} & \sd{.12} & \sd{.01} & \sd{0.1} & \sd{.05} & \sd{.02} & \sd{.08} & \sd{.01} & \sd{0.1}
      & \sd{.16} & \sd{.09} & \sd{.17} & \sd{.07} & \sd{0.6} \\
    \bottomrule
  \end{tabular}
  \caption{B2 and M2 at cap 1 and 1/6 (mean over 3 seeds, std below; CaRL is one released checkpoint; the other caps stay at 10). Succ.: success; DS: driving score; Coll.: collisions per km; Red: share of episodes with a red-light run; Speed: m/s.}
  \label{tab:cap}
\end{table*}

\begin{table}[t]
  \centering\footnotesize
  \setlength{\tabcolsep}{4.4pt}
  \begin{tabular}{@{}lccccccc@{}}
    \toprule
    & Succ.$\uparrow$ & DS$\uparrow$ & Coll.$\downarrow$ & Red$\downarrow$ & TTC$\downarrow$ & PET$\downarrow$
      & Stuck$\downarrow$ \\
    \midrule
    CaRL & 0.68 & \textbf{0.76} & 0.27 & \textbf{0.00} & 0.52 & 0.79 & 0.20 \\
    B0 & \textbf{0.69}{\scriptsize$\pm$.11} & 0.64 & 0.18 & 0.38 & 0.23 & 0.33 & \textbf{0.19} \\
    B1 & 0.44{\scriptsize$\pm$.28} & 0.54 & 0.07 & 0.01 & 0.11 & 0.17 & 0.44 \\
    B2 & 0.42{\scriptsize$\pm$.07} & 0.58 & 0.03 & 0.02 & 0.11 & 0.11 & 0.43 \\
    M1 & 0.26{\scriptsize$\pm$.27} & 0.37 & 0.03 & \textbf{0.00} & \textbf{0.09} & 0.11 & 0.64 \\
    M2 & 0.32{\scriptsize$\pm$.10} & 0.48 & \textbf{0.00} & 0.01 & 0.10 & \textbf{0.06} & 0.54 \\
    M3 & 0.20{\scriptsize$\pm$.08} & 0.36 & 0.08 & 0.02 & \textbf{0.09} & 0.07 & 0.67 \\
    \bottomrule
  \end{tabular}
  \caption{Town05 (held out from our fine-tuning), cap 1. Mean over 3 seeds ($\pm$ std for success). TTC: share
  of episodes with a minimum TTC below 1.5\,s; PET: share of pedestrian-crossing episodes with PET below 1.5\,s; Red: as in \cref{tab:cap}.}
  \label{tab:town05}
\end{table}

\begin{table}[t]
  \centering\footnotesize
  \setlength{\tabcolsep}{2.5pt}
  \begin{tabular}{@{}lcc@{}}
    \toprule
    & Thinking off & Thinking on \\
    \midrule
    Verifier pass, train / val & 82.6\% / 74.5\% & 88.7\% / 86.3\% \\
    Retrieval pool, train / val & 92.9\% / 90.9\% & 90.1\% / 87.8\% \\
    Mean speed cap & 13.2\,m/s & 9.0\,m/s \\
    Main rejection & lead, TTC off (695) & looser than clear (567) \\
    \bottomrule
  \end{tabular}
  \caption{Libraries built without thinking (M1, M2) and with thinking (M3) on 6{,}858 training and 1{,}468
  validation frames. Verifier pass: proposals that pass all four checks at the frame's nuScenes state.
  Retrieval pool: proposals that pass checks 1 and 3 and can be retrieved by M2 or M3, where all checks rerun in CARLA. Main rejection: most frequent failure on training frames (count).}
  \label{tab:library}
\end{table}

\begin{table}[t]
  \centering\footnotesize
  \setlength{\tabcolsep}{2.4pt}
  \begin{tabular}{@{}lcccccccccc@{}}
    \toprule
    & \multicolumn{2}{c}{Succ.\ T05} & \multicolumn{2}{c}{Coll.\ T05} & \multicolumn{2}{c}{Coll.\ long}
      & \multicolumn{2}{c}{Speed T05} & \multicolumn{2}{c}{Speed long} \\
    \cmidrule(lr){2-3}\cmidrule(lr){4-5}\cmidrule(lr){6-7}\cmidrule(lr){8-9}\cmidrule(l){10-11}
    & B2 & M2 & B2 & M2 & B2 & M2 & B2 & M2 & B2 & M2 \\
    \midrule
    Clear & .74 & .60 & .00 & .00 & .73 & .15 & 3.07 & 2.70 & 4.46 & 3.93 \\
    Rain & .61 & .56 & .41 & .10 & .49 & .31 & 2.96 & 2.67 & 3.48 & 2.40 \\
    Night & .69 & .72 & .19 & .00 & .37 & .15 & 2.57 & 2.55 & 4.42 & 3.15 \\
    Rain + night & .64 & .62 & .36 & .46 & .21 & .26 & 2.97 & 2.82 & 4.32 & 3.91 \\
    \bottomrule
  \end{tabular}
  \caption{B2 and M2 at cap 1/6 by weather (mean over 3 seeds). Succ.: success in Town05 (T05). Coll.:
  collisions per km in Town05 and on long routes. Speed: mean speed (m/s).}
  \label{tab:byweather}
\end{table}

Unless noted, numbers are means over three seeds (spread in \cref{tab:cap}); CaRL is a single released checkpoint.

\paragraph{Reward-only fine-tuning.}
Fine-tuning CaRL with our reward alone (B0) keeps its success rate (0.69 vs.\ 0.68 in Town05) and lowers its
collisions per km in all three settings (\cref{fig:safety}a). It also learns to run red lights, in 38\% of Town05
episodes, 23\% in Town03 and 60\% on long routes, against at most 2\% for CaRL (\cref{fig:safety}b). With a 60\,s training
episode, waiting at a red light costs time and the success bonus, and nothing in the reward forbids crossing
on red.

\paragraph{Safety and progress.}
At cap 1, every constrained group runs a red light in at most 5\% of the episodes and has fewer collisions per km than CaRL.
All of them include a red-light cost, which we did not test on its own. On the short Town05 routes, all five groups had lower success than CaRL (0.20--0.44 vs.\ 0.68).
Many of their episodes ended with the car standing still (\cref{tab:town05}), and in
\cref{fig:safety}a--c they sit in the lower right of each panel. They also brake hard two to three times as often as B0
(9.6--14.7 vs.\ 5.2 times per km in Town05), about as often as CaRL (10.9). Near misses fall as well: CaRL has a pedestrian PET below 1.5\,s in 79\% and 92\% of the pedestrian-crossing episodes in Town05 and Town03, against 6--29\% for the constrained groups, and the share of episodes with a minimum TTC below 1.5\,s falls from 0.52 to about 0.1 (\cref{tab:town05}). Their low collisions per km come
with low speeds: B2 and M2 average 1.5--2.4\,m/s, against 3.3--4.5\,m/s for CaRL and B0 (\cref{tab:cap}). At this cap we cannot tell safer decisions from plain
caution. With cap 1/6, B2 and M2 recover most of the success lost at cap 1. M2 then has fewer collisions than CaRL
in every setting (0.14 vs.\ 0.27, 0.08 vs.\ 0.54 and 0.22 vs.\ 0.77 per km) and a similar or higher driving score
(0.74 vs.\ 0.76, 0.67 vs.\ 0.67, 0.48 vs.\ 0.37). Compared with B0, which succeeds slightly more often, M2 runs red lights less often in all three settings. Its collisions are lower
than B0's in Town05 and Town03 but higher on long routes (0.22 vs.\ 0.17). It has fewer episodes with a minimum TTC below 1.5\,s in all three settings (\cref{fig:safety}c), while its pedestrian near misses are mixed: a PET below 1.5\,s occurs in 40\%, 50\% and 56\% of its episodes in Town05, Town03 and on long routes, against 33\%, 50\% and 71\% for B0. It also brakes hard more often, 10.9, 7.9 and 10.9 times per km, against 4.8--5.5 for B0 and 6.1--7.8 for B2 at cap 1/6.

\paragraph{VLM constraints vs.\ the weather table.}
In \cref{fig:safety}, B2 is drawn as diamonds and M2 as circles. At cap 1, M2 has lower success and driving scores than B2; it does better on some safety measures and worse on others. At cap 1/6 the two reach similar driving
scores (0.74 vs.\ 0.73, 0.67 vs.\ 0.67, 0.48 vs.\ 0.41), and M2 has fewer collisions: 21 in 141\,km, against 44
in 150\,km for B2, when collisions and distance are pooled over the three settings and seeds (0.15 vs.\ 0.29 per
km). The per-seed rates vary widely (\cref{tab:cap}). M2 has fewer collisions than B2 in six of the nine
seed-and-setting pairs, the same number in two and more in one. M2 also runs fewer red lights (1--7\% vs.\
11--27\% of episodes, most of B2's from one seed), drives more slowly (2.7 vs.\ 2.9, 3.2 vs.\ 3.6 and 3.4 vs.\
4.2\,m/s) and ends stuck more often, so part of the difference may come from caution. We did not run a
statistical test, and three seeds are not enough to establish a robust advantage. \cref{tab:byweather} splits the
comparison by weather. M2 is never faster than B2; it is up to 0.4\,m/s slower in Town05 and 0.4--1.3\,m/s
slower on long routes. Its lower collision rate is not concentrated in rain or at night. On long routes the gap is largest in clear weather, where B2 always uses the same limits and M2 can vary
the active constraints and their thresholds by scene. In rain at night, M2 has slightly more collisions per km
than B2 in Town05 and on long routes.

We also cannot say where the difference comes from. M2's constraints change with the scene through retrieval
and were chosen by a model that saw camera images, while the table knows only the weather class. The gain may
therefore come from scene dependence alone, from the images, or from the verifier, rather than from the VLM's
judgement; \cref{sec:conclusion} lists the missing controls. With the weather input and all five constrained groups at cap 1/6, we do not see this difference: B2 has fewer collisions than M2 (12 in 152\,km vs.\ 18 in 137\,km; without the input, 44 in 150\,km vs.\ 21 in 141\,km), all constrained groups reach driving scores of 0.68--0.74 in Town05 and 0.62--0.65 in Town03, and on long routes B1 and B2 score higher than M1 and M2 (0.52--0.56 vs.\ 0.46, within the spread across seeds) with fewer collisions (0.04--0.09 vs.\ 0.20--0.22 per km).

\paragraph{What the verifier changes.}
Offline, the verifier rejected 17\% of the training proposals made without thinking and 11\% of those made with
thinking (\cref{tab:library}). Without thinking, the most common error was to leave TTC off although a lead
vehicle was in front (\cref{fig:teaser}b). With thinking, it was usually a headway of about 2\,s in rain or at
night, below the 3\,s minimum for clear weather. During training, the online checks replaced the retrieved entry with
the hand-written weather limits in 22--25\% of M2's decisions. In about 7\% of all decisions, no entry was close enough on the final simulator step.
About 70\% of M2's policy decisions required no fallback to the weather table. The clearest effect we observe is lower variation across seeds. M1 and M2
have similar means at cap 1, but M2's success varies less across three seeds (standard deviation 0.10 vs.\ 0.27
in Town05 and 0.07 vs.\ 0.18 in Town03). One M1 seed stood still in all 96 Town05 episodes, and most of M1's
long-route collisions (0.41 per km) come from a single seed. We trained M1 at cap 1/6 only with the weather input.
There, M1 and M2 have nearly the same means and M1 does not vary more (standard deviation of Town05 success 0.02 vs.\ 0.13), so we see the lower variation only in the cap-1 runs; the two sets of runs differ in both the cap and the actor inputs. The library built with thinking (M3) is more conservative (mean
speed cap 9.0 vs.\ 13.2\,m/s) but not safer. With the weather input at cap 1/6, M3 is close to M2 (Town05 success 0.58 vs.\ 0.59, DS 0.68 vs.\ 0.73).

\section{Why the Multipliers Saturate}
\label{sec:analysis}

In the original B2 and M2 runs at cap 1/6, all six rate multipliers ended between about 0.14 and the cap. At cap 1,
the acceleration multiplier ends at the cap in every constrained run and the speed and headway multipliers in
most, while the TTC (0.35--0.85) and pedestrian (0.03--0.27) multipliers stay below it. In neither case are the rate budgets met: over the last sixth of
training, the TTC, headway, pedestrian and acceleration costs stay above their allowances in every constrained
run. M2 at cap 1/6, for example, has 47--69 simulator steps with a headway violation per episode, against an allowance of about 5. A
multiplier cannot rise above its cap, although it can still fall when the cost drops below the budget. While it stays there, the actor is trained against a fixed price $M_i$ per unit of excess
cost rather than against a multiplier that keeps growing while the
constraint is violated. The caps then set different maximum prices for violations, which is only a loose analogy to rule
hierarchies~\cite{censi2019rulebooks,tumova2013least}. Because the rate excess in \cref{eq:dual} is divided by
$H$, these multipliers also move slowly in both directions: B2's speed multiplier at cap 1 stays near 1 although
its speed cost ends below the allowance.

We think the main reason is that the reward and the constraints pull in different directions. The reward's
target speed, 0.8 times the road limit, is above the rain speed cap on urban roads (6.7 vs.\ 5.6\,m/s on a
30\,km/h road). The reward also allows full target speed from a 15\,m gap, which is a 2.2\,s headway at
6.7\,m/s, while the constraints ask for 3--4\,s, and the target speed ignores curves. During training, B2 at cap
1/6 has about 120 simulator steps with a speed violation per episode, against an allowance of about 5.
Aligning the reward with the active constraints may reduce this conflict; whether it prevents saturation is untested.

The caps themselves were set by hand: 10 for the always-on constraints, and 1 or 1/6 for the rate constraints,
where with 1/6 the six weighted rate costs add up to at most 1 per simulator step, the largest per-step speed reward; this bound leaves out the always-on costs. We tried only these two values. Because many multipliers end at the cap, the cap values strongly affect how much progress is given up for safety, although the
budgets still enter the dual updates. Future work could drop the caps once the reward agrees with the constraints, tune the multipliers
with PID control~\cite{stooke2020pid}, or derive the caps from an explicit ranking of the
rules~\cite{censi2019rulebooks}.

\section{Limitations and Conclusion}
\label{sec:conclusion}

For each fine-tuned group, we trained three policies from the same CaRL checkpoint using different random seeds. We report descriptive comparisons across these seeds. Without a hand-written scene-dependent rule set on the same seven features and a VLM run without images, we cannot tell how much of the difference between M2 and B2 comes from the VLM's judgement; the unverified library at cap 1/6 was trained only with the weather input. Town05 was used to pretrain CaRL, so our results show transfer after fine-tuning, not generalization to an unseen map. Only two hand-set caps were tried, and the rate budgets are not met. The planners use an oracle BEV and a simple weather model. The verifier checks longitudinal motion at three instants within one second and leaves the fallback limits unchecked. We also assume that constraints proposed for nuScenes scenes transfer to CARLA states.

Within these limits, offline VLM constraints screened by simple rules could replace a weather table for fine-tuning an RL planner, with similar driving scores at the lower cap. Next steps are the missing controls, more seeds, a reward that respects the constraints, and unseen towns.

{
    \small
    \bibliographystyle{ieeenat_fullname}
    \bibliography{main}
}

\end{document}

%% file: preamble.tex
\usepackage{array}
\graphicspath{{figures/}{../figures/}}